%% file: main.tex
\pdfoutput=1
\documentclass[11pt,a4paper]{article}

\usepackage[utf8]{inputenc}
\usepackage[T1]{fontenc}
\usepackage{lmodern}
\usepackage[margin=2.5cm,top=3cm,bottom=2.8cm,headheight=15pt]{geometry}
\usepackage{xcolor}
\usepackage{graphicx}
\usepackage{fancyhdr}
\usepackage{titlesec}
\usepackage{amsmath,amssymb}
\usepackage{booktabs}
\usepackage{caption}
\usepackage{enumitem}
\usepackage[numbers,sort&compress]{natbib}
\usepackage{tikz}
\usepackage{eso-pic}
\usepackage{tocloft}
\usepackage{colortbl}
\usepackage{float}
\usepackage[above]{placeins}   %
\usepackage{microtype}
\usepackage{multirow}
\usepackage{makecell}
\usepackage{hyperref}   %
\tocloftpagestyle{fancy}  %
\graphicspath{{figures/}}

\definecolor{MeshyLime}{HTML}{C5F955}
\definecolor{MeshyLimeDark}{HTML}{7DA82A}       %
\definecolor{MeshyBlack}{HTML}{181818}
\definecolor{MeshyPink}{HTML}{FF3E8F}
\definecolor{MeshyDarkGray}{HTML}{2A2A2A}
\definecolor{MeshyMidGray}{HTML}{666666}
\definecolor{MeshyLightGray}{HTML}{F5F5F5}
\definecolor{MeshyAccentLine}{HTML}{B8E86E}    %

\hypersetup{
    colorlinks=true,
    linkcolor=MeshyDarkGray,
    citecolor=MeshyLimeDark,
    urlcolor=MeshyPink,
    pdfauthor={Jiahao Chang; Chongjie Ye; Chuanyu Pan; Bowen Zhao; Hieu T. Nguyen; Yuanming Hu; Xiaoguang Han},
    pdftitle={TaskPart: Downstream-Oriented Part Decomposition of 3D Assets},
}



\titleformat{\section}
  {\Large\bfseries\color{MeshyBlack}}
  {\color{MeshyLimeDark}\thesection}{0.6em}{}

\titleformat{\subsection}
  {\large\bfseries\color{MeshyBlack}}
  {\color{MeshyLimeDark}\thesubsection}{0.5em}{}

\titleformat{\subsubsection}
  {\normalsize\bfseries\color{MeshyDarkGray}}
  {\color{MeshyPink!70}\thesubsubsection}{0.5em}{}

\titlespacing*{\section}{0pt}{2.0ex plus 0.6ex}{1.0ex plus 0.3ex}
\titlespacing*{\subsection}{0pt}{1.5ex plus 0.4ex}{0.7ex plus 0.2ex}
\titlespacing*{\subsubsection}{0pt}{1.2ex plus 0.3ex}{0.5ex plus 0.1ex}

\fancypagestyle{titlepage}{%
  \fancyhf{}%
  \fancyfoot[C]{%
    {\color{MeshyLime}\rule{12pt}{1.5pt}}\enspace
    {\small\color{MeshyMidGray}\thepage}\enspace
    {\color{MeshyLime}\rule{12pt}{1.5pt}}%
  }%
}

\newcommand{\meshyaccentbar}{%
  \AddToShipoutPictureBG*{%
    \AtPageUpperLeft{%
      \raisebox{-3.5pt}{%
        \color{MeshyLime}\rule{\paperwidth}{3.5pt}%
      }%
    }%
  }%
}

\setlist[itemize]{
  leftmargin=1.8em, nosep,
  label={\color{MeshyLime}\textbullet},
}
\setlist[enumerate]{
  leftmargin=1.8em, nosep,
  label={\color{MeshyBlack}\arabic*.},
}

\begin{document}

\meshyaccentbar
\thispagestyle{titlepage}

\noindent
\includegraphics[height=1.2cm]{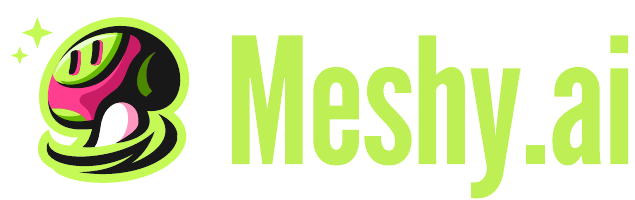}%

\vspace{4mm}

\noindent{\color{MeshyAccentLine}\rule{\textwidth}{1pt}}

\vspace{3mm}

\begin{center}
  {\fontsize{22}{26}\selectfont\bfseries\color{MeshyBlack}%
    TaskPart:\\[4pt]{\fontsize{17}{21}\selectfont Downstream-Oriented Part Decomposition\\[2pt] of 3D Assets}%
  }
\end{center}

\vspace{4mm}

\noindent{\color{MeshyAccentLine}\rule{\textwidth}{1pt}}

\vspace{4mm}

\begin{center}
  {\large\bfseries Meshy AI}

  \vspace{3mm}
  {\normalsize\color{MeshyMidGray}%
    Jiahao Chang\textsuperscript{1,2,\ddag},\quad Chongjie Ye\textsuperscript{2},\quad Chuanyu Pan\textsuperscript{1,\dag},\quad
    Bowen Zhao\textsuperscript{1},\\[2pt]
    Hieu T.~Nguyen\textsuperscript{1},\quad Yuanming Hu\textsuperscript{1},\quad Xiaoguang Han\textsuperscript{2,*}%
  }

  \vspace{2mm}
  {\small\color{MeshyMidGray}%
    \textsuperscript{1}Meshy AI\\[1pt]
    \textsuperscript{2}School of Science and Engineering, The Chinese University of Hong Kong, Shenzhen%
  }

  \vspace{2mm}
  {\small\color{MeshyMidGray}%
    \textsuperscript{\dag}Project leader\qquad \textsuperscript{*}Corresponding author\qquad
    \textsuperscript{\ddag}Work done during an internship at Meshy AI%
  }

  \vspace{2mm}
  {\small\color{MeshyMidGray}%
    Project page: \href{https://jiahao620.github.io/TaskPart/}{https://jiahao620.github.io/TaskPart/}%
  }
\end{center}

\vspace{4mm}

\noindent
\begin{tikzpicture}
  \node[
    draw=MeshyAccentLine, fill=white,
    rounded corners=5pt, line width=0.8pt,
    inner sep=14pt,
    text width=\dimexpr\textwidth-30pt,
  ] {%
    \begin{center}
      {\large\bfseries Abstract}
    \end{center}
    \vspace{0.3em}

    \small
    \input{sections/abstract}
  };
\end{tikzpicture}

\vspace{8mm}

\begin{figure}[H]
  \centering
  \includegraphics[width=0.96\linewidth]{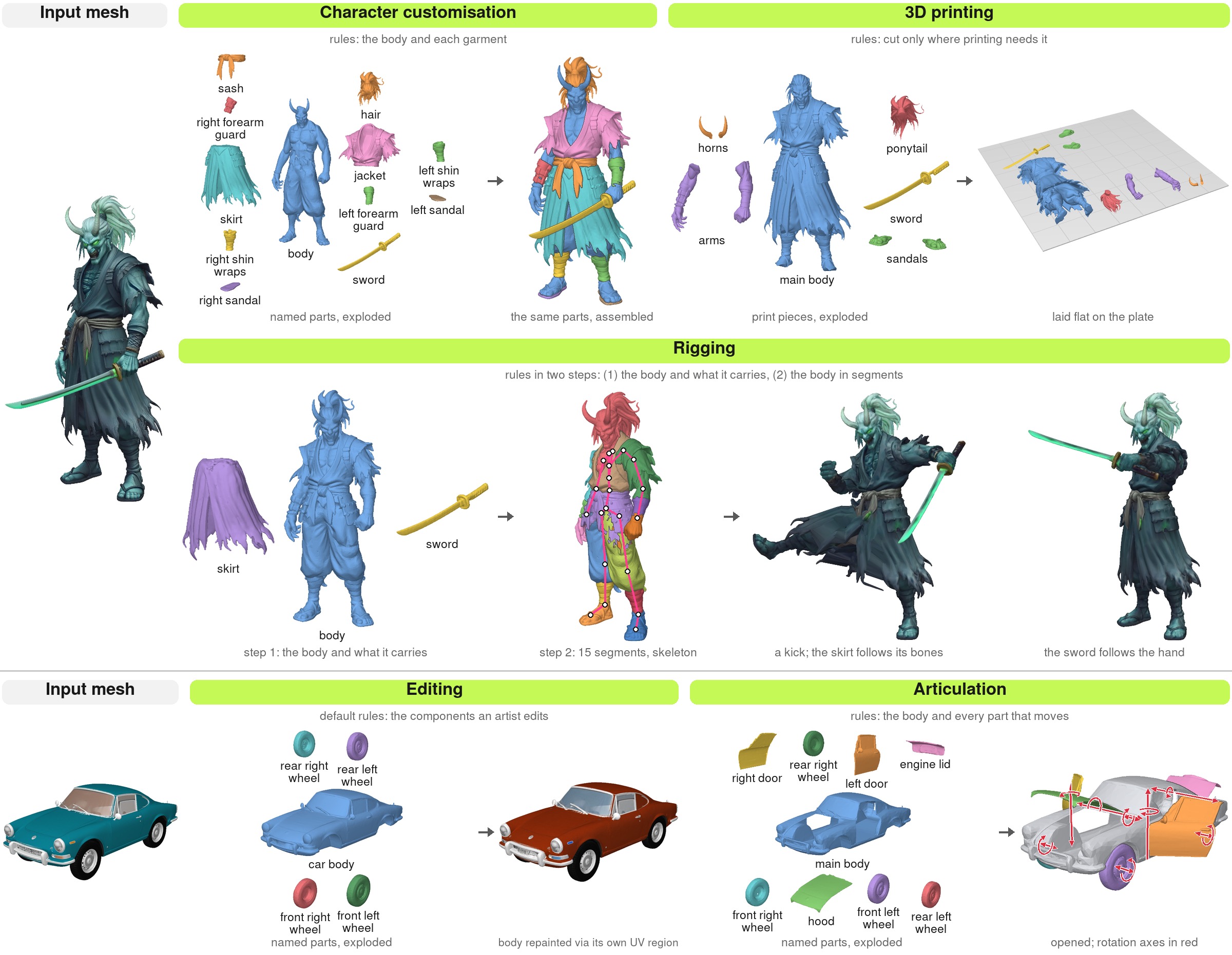}
  \caption{TaskPart decomposes a generated asset into named parts under the split rules of the downstream task.
  \textbf{Top:} one character under three rule sets. \emph{Character customisation} separates the body from each garment;
  \emph{3D printing} cuts only where printing needs a cut; \emph{rigging} separates the body from what it carries and divides it
  into fifteen segments, which correct a learned rig. The part named ``body'' is the bare body under the first and the body with
  its clothes under the last. \textbf{Bottom:} one car under two rule sets. \emph{Editing} (default rules) separates the car body
  from the wheels; \emph{articulation} separates every part that moves and recovers its joint. Parts are drawn in flat colours and
  exploded for display.}
  \label{fig:teaser}
\end{figure}

\vspace{-2mm}
\setcounter{tocdepth}{2}
{\setlength{\cftbeforesecskip}{1.5pt}\small\tableofcontents}
\newpage

\input{sections/01_intro}
\input{sections/02_related}
\input{sections/03_method}
\input{sections/05_experiments}
\FloatBarrier
\input{sections/07_conclusion}

\renewcommand{\refname}{{\color{MeshyLimeDark}References}}

\bibliographystyle{unsrtnat}
\bibliography{references}

\end{document}

%% file: sections/abstract.tex
Generated 3D assets typically arrive as a single fused surface, yet the tasks that put them to use need parts, and each task needs its own:
an articulated object needs its moving components, a character its body apart from clothing and props, and a printed figure pieces
that print separately. Existing part methods, however, are built without the downstream task in mind: what counts as a part is fixed
by a granularity parameter, by the training annotations or by user-supplied names, not by what the parts are for. We present TaskPart, a part decomposition system in which the
downstream task decides the parts. Each task is specified by split rules that say which parts to separate and where each part ends.
Given an asset, a language model plans named parts under these rules, and an image model segments them in multiple rendered views
under the same rules, so that the boundary of a part follows the task and not its name alone. TexFuse, a flow model that treats part labels as a texture in a structured 3D
latent space, then lifts this multi-view segmentation to a consistent segmentation of the 3D surface, and PartFill, a coarse-to-fine
cascade of part-aware flow models, generates the complete geometry of every part from the labelled surface. By switching the split
rules, TaskPart adapts the decomposition of the same asset to different downstream tasks (Figure~\ref{fig:teaser}) and delivers parts that each task can use
directly. Experiments on a benchmark with human part annotations show that TaskPart decomposes objects more accurately than recent
part segmentation and part generation methods, and that its parts benefit a range of downstream applications, including
articulation, rigging, 3D printing and export.

%% file: sections/01_intro.tex
\section{Introduction}
\label{sec:intro}

Parts are what make a 3D asset usable beyond viewing. A simulator needs the doors, the hood and the wheels of a car as separate
rigid bodies connected by joints; a rigger needs a character's body apart from the props it carries, so that the body bends with the
skeleton while each prop follows a single bone rigidly; a character whose outfit is to be exchanged needs each garment apart from
the body; a 3D printer needs pieces that print separately and join along inconspicuous seams; an artist who re-textures one
component of an asset needs it as its own mesh and its own region of the UV atlas. Assets modelled by hand usually carry such
structure, because artists build them part by part. Generated assets mostly do not: mainstream commercial image-to-3D and text-to-3D models, like 3D scans,
typically return a single fused surface. As generated geometry and texture approach production quality, decomposing such a surface into the parts
that a downstream task needs has become a central step in scalable 3D content creation.

One line of work addresses this step as 3D part segmentation. PartField~\cite{partfield} and SAMPart3D~\cite{sampart3d} learn
feature fields whose clusters give parts at any granularity, P3-SAM~\cite{p3sam} segments natively in 3D, and
PartLLM~\cite{partllm} segments the parts named in a text prompt. These methods are attractive because they apply to any shape
without category-specific training. They are, however, agnostic to what the parts are for. Class-agnostic methods return unnamed
regions at a granularity set by a hyper-parameter, and which regions suit a given task is left to the user. Text-driven methods
such as PartLLM attach names, but the text they accept is a list of part names or a granularity level, not a description of the
task. They also learn which region a name refers to from part-annotated 3D data, which is far scarcer than the image and text data
behind 2D foundation models, so their generalisation to new kinds of objects and parts is hard to guarantee. The output of both,
moreover, is a labelling of the surface rather than a set of parts, so further processing is needed before a part can be moved or edited on its own.

A second line of work therefore generates parts as complete shapes. HoloPart~\cite{holopart} completes given segments into full
shapes, OmniPart~\cite{omnipart} and PartCrafter~\cite{partcrafter} generate part-decomposed objects from an image,
X-Part~\cite{xpart} generates high-fidelity parts from part bounding boxes and point-wise semantic features, and CubePart~\cite{cubepart} decomposes a
mesh into parts named by the user. Yet complete parts do not resolve the deeper mismatch: what counts as a part depends on the task,
and a decomposition that is right for one task is wrong for another. By default, each of these models splits an object the way its
training data was annotated, and a user can steer the result only by supplying a segmentation, masks or boxes, a number of parts,
or a list of part names. Working out which parts a task needs is thus left to the user. A list of names, moreover, says which
parts are wanted but little about where each of them ends: in Figure~\ref{fig:teaser}, the part named ``body'' is the bare body
when the garments are to be exchanged, and the body together with its clothes when the character is to be rigged. None of these
models takes the task itself as an input.

Letting the downstream task decide the parts is a natural response to this mismatch, but two challenges stand in the way. First, a
task-specific decomposition is specified by rules in natural language that say which parts to separate and where each part ends,
and following such rules on arbitrary assets requires the
open-vocabulary understanding that today only large language and image models provide. These models, however, read and write
text and images, not 3D assets: they see an asset only through its renderings and can mark its parts only in those images. The
challenge is to use their understanding fully and efficiently in 3D, turning what they express in a handful of rendered views into
one consistent labelling of the whole surface. This is hard because the masks that a 2D model produces for different views of one asset are
imperfect and not always consistent with one another, and a labelling of the surface inherits these errors unless the lifting step
corrects them. Second, a labelling of the surface is not yet a set of parts: a downstream task needs every part as a complete
shape, so each part has to be generated in full from the region of the surface that carries its label. This generation has to follow
the decomposition that the labels give, because the rules change with the task; it has to complete each part from the shape and not merely copy the borders of the labels; and it has to let parts
overlap in space, as a body and the jacket over it do.

We present TaskPart, a part decomposition system that addresses both challenges. Given a 3D asset and a downstream task,
TaskPart returns named, complete part meshes in two stages (Figure~\ref{fig:pipeline}). In \emph{surface labelling}, a language model
plans the parts under split rules written for the task, giving each part a name and a short description. An image model then
segments the planned parts in multiple rendered views by painting each in its own colour. It is given the rules as well as the plan,
so that the boundary of a part follows the task and not its name alone. A self-check loop verifies the painted views against the
plan and, when a check fails, returns feedback to the language model and the image model, which revise the plan or the painted
views. TexFuse, a flow model that treats part labels as a texture in a structured 3D latent space, then lifts this multi-view
segmentation to a consistent segmentation of the whole surface. In \emph{part completion}, PartFill generates the complete geometry of every labelled part: a part-voxel flow model
first generates the voxels of all parts in a multi-slot latent that lets them overlap, and a two-level part-latent cascade then
generates their surfaces jointly. This division of labour is deliberate. Even millions of 3D assets are far fewer than the images
and text behind large language and image models, so the understanding of an asset is left to these models, which express it in the
plan and in the painted views. TexFuse and PartFill are conditioned on this output and learn only the geometry: lifting the views
to the surface and completing the parts. Task flows finally turn the parts into what each task consumes, such as articulated objects, rigs and print
pieces, or simplified and UV-unwrapped part meshes, optionally remeshed into quads. All tasks share the same models, and switching the split rules
changes how the same asset is decomposed: in Figure~\ref{fig:teaser}, one character is split for customisation, for rigging and for 3D
printing, and one car for editing and for articulation.

The contributions of this report are summarised as follows:
\begin{itemize}[itemsep=3pt]
  \item We present TaskPart, a part decomposition system in which the downstream task decides the parts: split rules written for
        the task tell a language model which parts to plan and an image model where each part ends, so that the decomposition does
        not rest on part names alone, and a self-check loop verifies the result against the plan.
  \item To carry this decomposition from 2D views to 3D parts, we introduce two flow models. TexFuse casts multi-view label fusion
        as texture generation in a structured 3D latent space, replacing projection and per-face voting, and PartFill generates the
        complete geometry of all parts of a labelled surface with a multi-slot part-voxel flow model and a two-level part-latent
        cascade.
  \item Experiments on a benchmark with human part annotations show that TaskPart decomposes objects more accurately than recent
        part segmentation and part generation methods, and that its parts benefit a range of downstream applications, including
        articulation, rigging, 3D printing and export.
\end{itemize}

%% file: sections/02_related.tex
\section{Related Work}
\label{sec:related}

\subsection{3D Part Segmentation}
Part segmentation assigns every surface point of a shape to a part. Supervised methods trained on PartNet~\cite{partnet} are limited
to its categories and part definitions. Open-world methods lift 2D foundation models to 3D: PartSLIP~\cite{partslip} uses an
image-language detector, SAMPart3D~\cite{sampart3d} distils 2D features into a scale-conditioned 3D field, and
PartField~\cite{partfield} learns a feed-forward feature field whose clusters give parts at any granularity. P3-SAM~\cite{p3sam}
segments natively in 3D, and PartLLM~\cite{partllm} segments parts named in text with a multimodal language model trained on
part-annotated 3D datasets. The class-agnostic methods return unnamed regions at a granularity set by a parameter. PartLLM attaches
names, but the text it accepts is a list of part names or a granularity level, and it learns which region a name refers to from 3D
annotations. None of these methods takes the downstream task into account, and all of them return a labelling of the surface rather
than complete parts. Our first stage also labels the surface, but split rules written for the downstream task say which parts to
separate and where each part ends, large language and image models supply the semantics, a self-check loop verifies their
multi-view segmentation against the plan, and a learned model (TexFuse) lifts it to the 3D surface.

\subsection{Part-Aware 3D Generation and Completion}
A second line generates or completes parts as separate shapes. HoloPart~\cite{holopart} completes segmented parts into full
shapes; OmniPart~\cite{omnipart} and PartCrafter~\cite{partcrafter} generate part-decomposed objects from an image; X-Part~\cite{xpart}
generates high-fidelity parts conditioned on part bounding boxes and point-wise semantic features; CubePart~\cite{cubepart}, an open-vocabulary
part-controllable generator, decomposes an input mesh into one part mesh per given part name, for up to eight names;
SAM3D-Part~\cite{sam3dpart} generates one part of an existing mesh at a time, the part a user selects by clicking on a rendered view. These methods
build on structured 3D latents~\cite{trellis,trellis2} and large shape models~\cite{hunyuan3d}, as does PartFill, our second stage. By
default they split an object the way their training data was annotated. A user can steer them with a click, a segmentation, masks or boxes,
a number of parts, or a list of part names, but a name says little about where a part ends, and none of them takes the task as an
input. PartFill instead completes the surface that the first stage has labelled under the rules of the task: it generates the
complete geometry of all parts of an object jointly, in a multi-slot latent that lets parts overlap; it follows the decomposition
that the labels give instead of one of its own, and it is trained to decide from the shape where each complete part ends, instead of copying the borders of the labels.

\subsection{Parts in Downstream Tasks}
Articulation methods recover movable parts and joints: Articulate-Anything~\cite{articulate_anything} retrieves and programs them
with vision-language models, SINGAPO~\cite{singapo} generates articulated parts from a single image, and
Particulate~\cite{particulate} predicts parts and joint parameters feed-forward from a mesh and introduces the Lightwheel
benchmark~\cite{lightwheel}, on which Articraft~\cite{articraft} reports further results. Most are trained on
PartNet-Mobility~\cite{sapien}, whose CAD models keep their interior geometry and their parts as separate components; generated
assets typically have neither. For characters, RigNet~\cite{rignet}, UniRig~\cite{unirig}, MagicArticulate~\cite{magicarticulate},
Puppeteer~\cite{puppeteer} and SkinTokens~\cite{skintokens} predict skeletons and skinning weights with increasingly large models
trained on rigged assets. Field-aligned quad remeshers such as Instant Meshes~\cite{instant_meshes} and
QuadriFlow~\cite{quadriflow}, the feature-line driven QuadWild~\cite{quadwild,quadwild_bimdf} and learned cross
fields~\cite{neurcross} optimise element quality for a single surface; UV unwrappers such as xatlas~\cite{xatlas} grow charts under a
distortion budget, and PartUV~\cite{partuv} shows that a part decomposition yields fewer charts and shorter seams. For fabrication,
Chopper~\cite{chopper} partitions a model into printable pieces and Karasik et al.~\cite{karasik2019} search plane cuts for
support-free printing. Each of these methods is built for one task. TaskPart is not meant to replace them: the task decides the
parts, task flows hand the named, complete parts to each task, and we ask what such parts add there. For articulation, which has a public
benchmark in Lightwheel, we evaluate on it and compare with a method built for the task.

%% file: sections/03_method.tex
\section{Method}
\label{sec:method}

\begin{figure}[t]
  \centering
  \includegraphics[width=\linewidth]{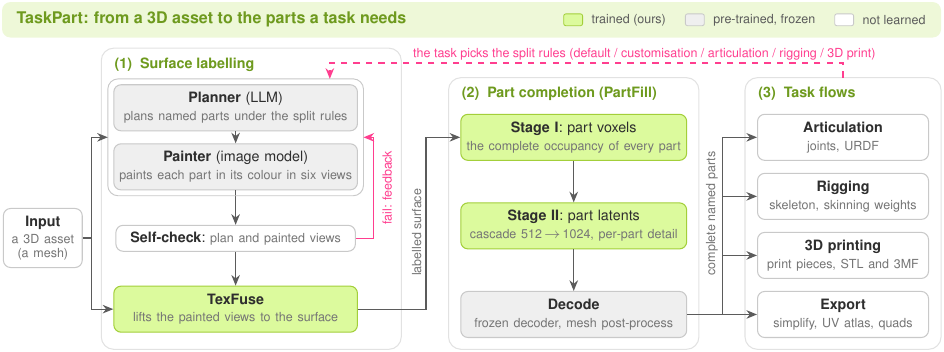}
  \caption{Overview of TaskPart. \textbf{Surface labelling:} a language model (the planner) plans named parts under the split rules
  of the downstream task, an image model (the painter) segments them in six rendered views under the same rules, a self-check loop
  verifies the painted views against the plan and, when a check fails, returns feedback to the planner and the painter, which
  revise the plan or the painted views, and TexFuse lifts the segmentation to the surface.
  \textbf{Part completion:} PartFill, a part-voxel flow model and a two-level part-latent cascade, generates the complete
  geometry of every part. \textbf{Task flows} turn the parts into what each task consumes.}
  \label{fig:pipeline}
\end{figure}

Given a 3D asset, as a triangle mesh, and a downstream task, TaskPart returns a set of named, complete part
meshes in the frame and units of the input, together with the deliverable that the task consumes. It works in two stages
(Figure~\ref{fig:pipeline}). \emph{Surface labelling} assigns every face of the input to a named part: a language model plans the
parts under the split rules of the task, an image model segments them in multiple rendered views, and a self-check loop verifies
the painted views against the plan and, when a check fails, returns feedback to the language model and the image model, which
revise the plan or the painted views (Section~\ref{sec:rules}); TexFuse then lifts the multi-view segmentation to the surface
(Section~\ref{sec:texfuse}).
\emph{Part completion} then generates the complete geometry of every labelled part with PartFill, a part-voxel flow model followed by a
two-level part-latent cascade (Section~\ref{sec:completion-method}). Task flows finally turn the parts into articulated objects, rigs, print pieces,
or simplified and UV-unwrapped part meshes, optionally remeshed into quads (Section~\ref{sec:flows}). Apart from one VAE, all models we train are flow-matching
transformers~\cite{flowmatching,dit} with the linear interpolation schedule of rectified flow~\cite{rectifiedflow}; their training
data is described in Section~\ref{sec:data}.

\subsection{Split Rules, Planning and Multi-View Segmentation}
\label{sec:rules}

The split rules of a task are written in natural language, and following them on arbitrary assets requires the open-vocabulary
understanding of large language and image models. These models read and write text and images, so surface labelling starts in 2D: a
language model plans the parts from renderings of the asset, and an image model marks them in the renderings.

\paragraph{Split rules.}
A downstream task is specified by a \emph{rule set}: a short block of instructions in natural language that says which parts to
separate and where each part ends. The planner, the painter and the checks each receive their part of the same rule set, so that
the three agree on the decomposition. Five rule sets cover the tasks in this report:
\begin{itemize}
  \item \textbf{default}: the parts an artist would edit separately, such as components, accessories and clothing layers. A part
        ends at a geometric seam, such as a joint, the edge of a layer or the border of a component.
  \item \textbf{character customisation}: a body plus each separable piece of clothing and equipment. The body is one part, and a
        garment ends at its own edge (a collar, a cuff, a hem), also where it lies flush on the skin.
  \item \textbf{articulation}: the main body plus every part that moves on its own on the real object, however small (doors,
        drawers, lids, wheels, knobs, levers, arm links); what does not move on the real object belongs to the part it is fixed
        to. A moving part ends at the gap around it, and a handle or a hinge fixed to it belongs to it.
  \item \textbf{rigging}, applied in two steps. Step~1 separates a character's body, with its close-fitting clothes, from what it
        carries or what hangs from it (a weapon, a bag, a cape, a free-hanging skirt); each of these ends where it meets the body.
        Step~2 divides the body into the segments of a skeleton template, which a multimodal LLM settles from renders of the
        asset before step~1: the fifteen segments of a humanoid (head, torso, hips, upper arms, forearms, hands, upper legs, lower
        legs, feet), the twelve of a quadruped (head, neck, chest, hips, and an upper and a lower segment of each leg), or, for a
        body that fits neither, a template that the LLM writes for it, naming its segments and what each hangs from. A segment
        ends at a joint, and a sleeve, a glove or a boot belongs to the segment it covers.
  \item \textbf{3D print}: pieces cut only where printing needs a cut: a thin protrusion at its root so that it prints lying flat,
        a base, and separately built components. A change of colour is not a boundary: a belt or a painted stripe belongs to the
        piece it is on.
\end{itemize}
The same name thus denotes different regions under different rule sets: the ``body'' of a character is the bare body under the
character-customisation rules, and the body with its close-fitting clothes under step~1 of the rigging rules
(Figure~\ref{fig:teaser}). A user can also add a free-text request to any rule set; it is given to the planner and to the painter,
and it takes precedence over the rules.

\paragraph{Planner.}
The input is first oriented: a vision-language model decides its up axis and front from renders, and a detected symmetry plane
fixes the remaining rotation, so that all later views share one frame. A language model (GPT-6 in all our experiments), which we
call the planner, then sees six renders of the object and returns the part list under the active rule set, with a name, a short
description and a palette colour for every part. The palette spreads the hues evenly around the colour wheel and places the colours
of touching parts far apart, because a blend of two neighbouring hues along a part border would otherwise read as a third part.

\paragraph{Multi-view segmentation.}
An image model (Gemini 3.1 Flash Image~\cite{gemini_image}), which we call the painter, segments the planned parts in six rendered
views by painting every part in its flat colour. The six cameras are fixed: front, back and four oblique views, two from above and
two from below, and the painter receives the six renders as one grid. Together with the grid, the painter is given the plan, that
is, the name, the description and the colour of every part, and its own part of the rule set, which states where the colour of a
part ends. The part borders in the painted views therefore follow the task and not the part names alone.

\paragraph{Self-check.}
\label{sec:selfcheck-method}
The plan and the painted views can be wrong in ways that the fusion that follows cannot correct: a plan can break the split rules,
and a part can be painted on the wrong region or not painted at all. A self-check loop therefore verifies the painted views against
the plan before they are lifted to the surface. A multimodal LLM reviews the six painted views against the plan (the \emph{paint
check}). Like the planner and the painter, it is given its own part of the rule set, so that it judges the painting by the rules of
the task and not by the part names alone. A rule check verifies that every planned part appears in the painted views. The
problems they report are returned as feedback. A problem of the painting keeps the plan and leads to a local repaint of the
offending part or, when the same problem comes back, to a fresh painting in new colours; a problem of the plan leads to a new plan
that takes the problem as an additional requirement. A painting is lifted to the surface only when it passes the checks; after
three paintings, the one with the fewest problems is lifted. Section~\ref{sec:ablation} measures the contribution of
this loop.

\newpage   %
\subsection{TexFuse: Lifting the Multi-View Segmentation to the Surface}
\label{sec:texfuse}

The six painted views have to become one label for every face of the input, a step known as multi-view label fusion. Two
properties of the painted views make it hard. First, they are imperfect and not always consistent with one another: the border of a
painted region lies about a pixel off the geometry, a small part may be painted in one view and left unpainted in another, and a
block of one part may take the colour of its neighbour. On 3{,}000 assets, the views disagree on 11\% of the surface area that more than
one of them sees. Second, six views do not show the whole surface: 22\% of it is seen in no view and 23\% in exactly one. A natural
first approach, and the one we started from, projects every painted view onto the mesh, lets the views vote on each face,
regularises the votes along the surface and fills in the faces that no view sees. Voting, however, only selects among the labels
that the views propose. Where a single view sees a face, its error is copied to the surface; the regulariser that removes small
errors also erases thin parts like belts and straps; and the unseen surface is filled by extrapolation. A labelling obtained in this
way inherits the errors of the image model instead of correcting them.

\paragraph{Labels as a texture.}
We instead cast fusion as conditional generation in 3D. A part labelling is a texture in which every part has one flat colour, and
TRELLIS.2~\cite{trellis2} provides a generative model for exactly this modality: a flow transformer that generates the texture of a
given shape from an image in a structured latent space. Its texture autoencoder represents flat label textures almost losslessly; in
a round-trip test, 99.8\% of the voxels keep their label. TexFuse fine-tunes this model to generate the label texture of the input
shape from the six painted views. Unlike voting, it does not select among the labels that the views propose: it generates the labels
of the whole surface at once, and it is trained to recover the complete, correct labelling from views that carry simulated errors
of the image model. Where the views disagree, it can therefore overrule a stray stroke instead of copying it to the surface, and
the surface that no view sees is generated from a learned prior rather than filled by extrapolation.

\paragraph{Formulation.}
Let $\mathcal{S}=\{(p_i,s_i)\}_{i=1}^{N}$ be the shape latent of the object's shell, computed by the frozen TRELLIS.2 shape
encoder: the $p_i$ are the occupied cells of a sparse $64^3$ grid and $s_i\in\mathbb{R}^{32}$. The label texture colours every voxel
of the decoded $1024^3$ shell with the palette colour of its part; the frozen texture encoder maps it to a latent
$x_0=\{x_i\in\mathbb{R}^{32}\}_{i=1}^{N}$ on the same cells. TexFuse is a velocity field $v_\theta$ trained by conditional flow
matching,
\begin{equation}
  x_t=(1-t)\,x_0+t\,\epsilon,\qquad
  \mathcal{L}_{\mathrm{FM}}=\mathbb{E}_{x_0,\epsilon,t}\,\bigl\lVert v_\theta\bigl([x_t\,\Vert\,\mathcal{S}],\,t,\,\mathcal{C}\bigr)-(\epsilon-x_0)\bigr\rVert_2^2 ,
  \label{eq:fm}
\end{equation}
where $\epsilon\sim\mathcal{N}(0,I)$, $t\sim\mathcal{U}(0,1)$, $[\cdot\,\Vert\,\cdot]$ concatenates the channels at every cell, and
$\mathcal{C}$ denotes the image tokens of the painted views. At inference the flow is integrated from noise in 12 steps.

\begin{figure}[t]
  \centering
  \includegraphics[width=\linewidth]{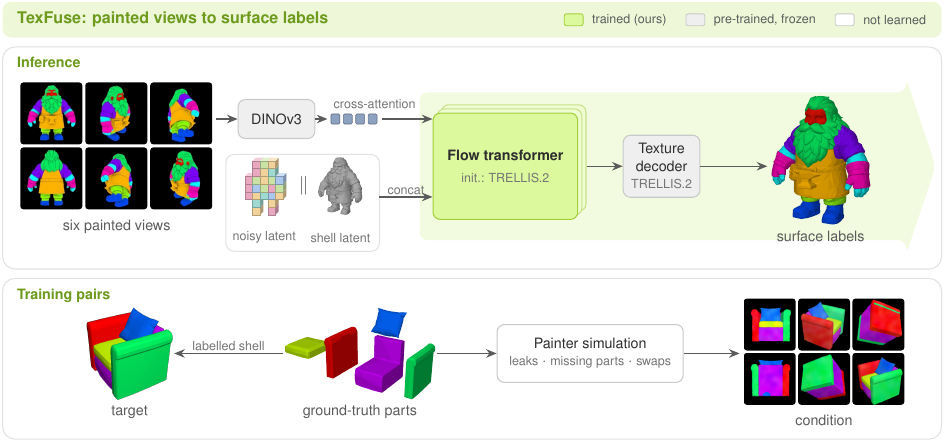}
  \caption{TexFuse. \textbf{Inference:} the noisy label-texture latent is concatenated with the shape latent of the object's shell
  and denoised by a flow transformer that attends to the six painted views; the decoded colours are matched to the planned palette
  and transferred to the faces. \textbf{Training pairs} are built from ground-truth parts, with the condition views passed through
  a simulation of the painter. The inference example is a generated asset, labelled by an earlier checkpoint of TexFuse; the
  training example is an object of the training set.}
  \label{fig:texfuse}
\end{figure}

\paragraph{Architecture.}
TexFuse keeps the architecture of TRELLIS.2's image-and-shape-to-texture flow transformer and fine-tunes all of its parameters
(Figure~\ref{fig:texfuse}). The six painted views are encoded by a frozen DINOv3 ViT-L/16~\cite{dinov3}, and
their tokens are attended by cross-attention in every block.

\paragraph{From latent to labels.}
The frozen TRELLIS.2 texture decoder turns the generated latent into a coloured $1024^3$ voxel grid. The peaks of the hue histogram
of the decoded colours are matched to the planned palette by an optimal assignment, and every face of the input takes the label of
its nearest voxel.

\paragraph{Simulating the errors of the image model.}
TexFuse can correct the errors of the painted views only if it meets such errors in training. A training pair is built from a
part-annotated object (Section~\ref{sec:data}) and consists of a target and a condition. The target is the correct label texture: the
object's shell is decoded into voxels, and every voxel takes the colour of the nearest ground-truth part, with $K$ evenly spaced
hues for $K$ parts. The condition is this coloured shell rendered from the painter's six cameras, the views that a perfect painter
would return. A model trained on such clean views would learn to copy them to the surface, and at inference it would copy the errors
of the image model as well. The views therefore pass through a \emph{painter simulation} that adds such errors, so that the model
has to recover the correct labelling from imperfect views. We measured these errors on 7{,}000 objects painted by the image model. They are local and of a
few recurring kinds: part borders lie within about a pixel of the geometry, and the painted region is slightly dilated; colours are
shaded and drift by a few degrees in hue; and in some views a small patch, usually bounded by creases of the geometry, takes the
colour of a neighbouring part. Beyond these, the painted views are largely correct, which is why they can serve as the condition and
why a simple simulation prepares the model for their errors. The simulation adds these errors on the fly: in a view, the colour of a part may leak into a neighbour along a crease, a small part may be left unpainted,
and two parts may swap colours; colours are shaded and shifted in hue and saturation; and the image is slightly deformed, resampled
and compressed. Some examples stay clean, and some keep only a subset of the six views, so that the model also learns to label a
surface from partial evidence.

\subsection{PartFill: Part Completion}
\label{sec:completion-method}

A labelled surface is not yet a set of parts: every part has to be generated as a complete shape from the region of the surface
that carries its label. Three requirements shape the design of PartFill. It has to follow the decomposition that the labels give,
so it is conditioned on the labelled surface and treats the parts as unnamed slots, generating one complete part per label. It has to
generate complete shapes, and a complete part does not end at the border of its label: it continues under its neighbours and shares
a region with them. Each stage is therefore trained with an augmented condition, so that it reads from the labels which part a
region belongs to and decides from the shape where the part ends; the second stage can in turn revise the voxels it receives. And
since complete parts overlap in space, the parts of an object are represented in a multi-slot latent in which a voxel may
belong to several parts. PartFill works in
two stages, following the coarse-to-fine factorisation of structured-latent
generators~\cite{trellis,trellis2}. \textbf{Stage~I} generates, for every labelled part, the complete set of voxels it occupies at $64^3$
resolution, not only those on the input surface. \textbf{Stage~II} generates the surface of every part as a structured shape latent on
these voxels, first at $512^3$ and then at $1024^3$ resolution. Every part keeps the name of its label.

\begin{figure}[t]
  \centering
  \includegraphics[width=\linewidth]{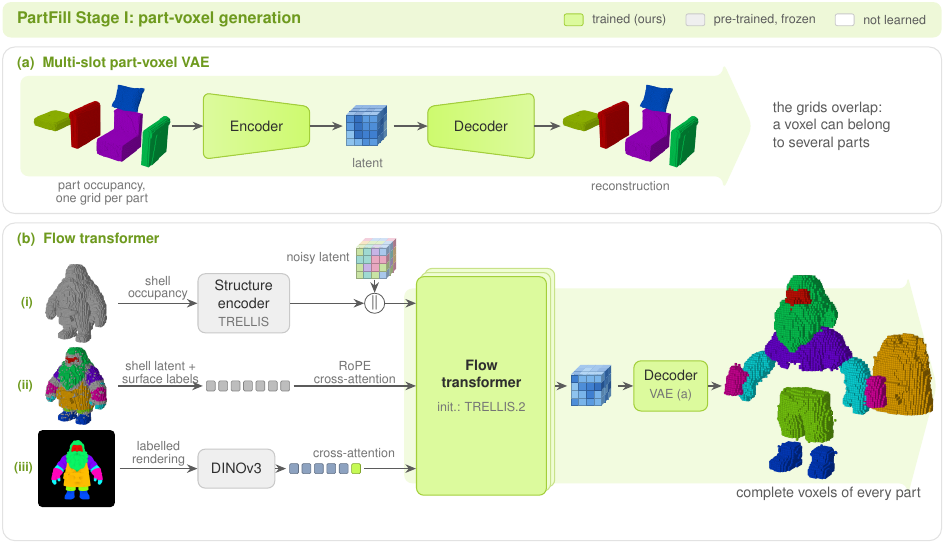}
  \caption{PartFill, Stage~I. (a) The multi-slot part-voxel VAE compresses the $64^3$ occupancy of up to 16 overlapping parts into one
  $16^3\times32$ latent; the example is an object of the training set and its reconstruction. (b) A flow transformer generates this
  latent from three conditions: (i)~the occupancy of the object's shell, (ii)~the shell's shape latent with the surface labels, and
  (iii)~one rendering of the labelled surface. The example is the asset of Figure~\ref{fig:texfuse}; the output is drawn with the
  parts moved apart.}
  \label{fig:stage1}
\end{figure}

\paragraph{Multi-slot part-voxel VAE.}
Complete parts overlap in volume: a body continues under a jacket, and two parts in contact share the voxels
along their interface. Stage~I therefore cannot generate one label per voxel. We represent the parts of an object as a multi-slot
occupancy $O\in\{0,1\}^{K\times64\times64\times64}$ with up to $K=16$ slots, in which a voxel may be set in several slots, and
compress it with a VAE into a single latent $z\in\mathbb{R}^{16\times16\times16\times32}$ (Figure~\ref{fig:stage1}a). The encoder
receives the occupancy of the object with the part identity of every voxel as a multi-hot code over the slots; the decoder
predicts the occupancy and, for every voxel, 16 independent slot logits. Encoder and decoder are 3D
convolutional networks with a four-layer transformer at $16^3$ resolution.

\paragraph{Stage I: part-voxel flow.}
Stage~I generates the latent $z$ of the complete part voxels from the labelled surface, with a flow transformer over the $16^3$
latent tokens that is trained with the objective of Eq.~\eqref{eq:fm}. The transformer
is initialised from the image-to-structure flow of TRELLIS.2~\cite{trellis2}, with its layers widened. The labelled
surface reaches the model in three forms, each for a different purpose (Figure~\ref{fig:stage1}b). (i)~To tell the model where the
object is, the occupancy of the object's shell is encoded by the frozen structure encoder of TRELLIS~\cite{trellis} into 8 channels
on the $16^3$ grid and concatenated with the noisy latent, cell by cell. (ii)~To tell it which part each region of the surface belongs
to, every shell voxel carries its shape latent together with 16 bits, one per slot, that mark the parts labelled there; this
labelled shell is read by a dedicated cross-attention branch in every second block. The labels are
given only in the interior of each part on the surface; the band along a border is left to the model. (iii)~To
complement these two local conditions with a view of the object as a whole, we keep the image cross-attention of the pre-trained
model: one rendering of the labelled surface is encoded by DINOv3 at 640 pixels and attended together with a learned token for its
camera.

The second condition carries the output of the labelling stage, and the generator should use it locally: a generated cell next to a
shell voxel labelled ``door'' most likely belongs to the door. The branch that reads it therefore uses rotary position encoding on
both sides. With $y_i$ the feature of the generated token at position $p_i$ and $h_j$ the shell token at position $r_j$, its
attention logits are
\begin{equation}
  a_{ij}=\bigl(R(p_i)\,q_i\bigr)^{\!\top}\bigl(R(r_j)\,k_j\bigr)=q_i^{\top}R(r_j-p_i)\,k_j,
  \qquad q_i=\mathrm{norm}(W_q\,y_i),\quad k_j=\mathrm{norm}(W_k\,h_j),
  \label{eq:rope}
\end{equation}
where $R(\cdot)$ is the block-diagonal rotation of rotary position encoding~\cite{rope} and $\mathrm{norm}$ is an RMS normalisation.
The logits depend on the two positions only through their offset, so the model learns once how a generated cell relates to the
labelled shell around it, wherever the cell lies.

\begin{figure}[t]
  \centering
  \includegraphics[width=\linewidth]{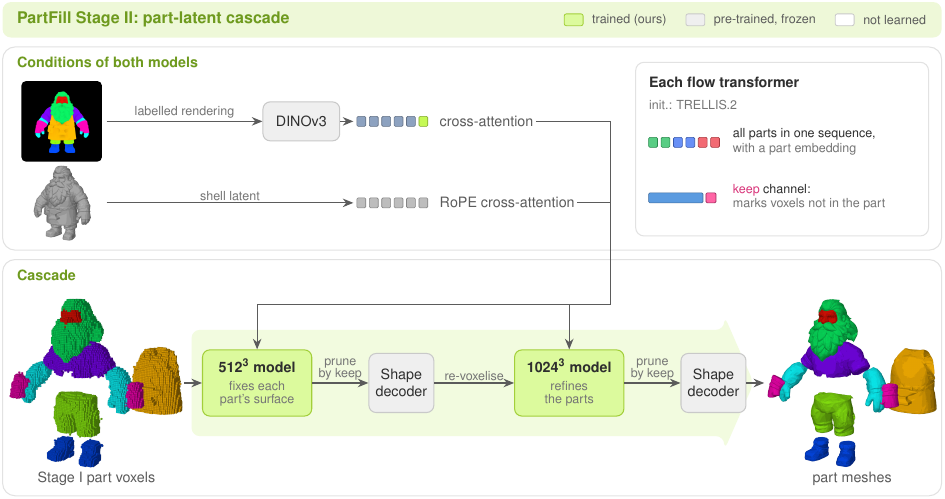}
  \caption{PartFill, Stage~II. All parts of an object are generated jointly as shape-latent tokens tagged with a part embedding. The
  $512^3$ model fixes the surface of every part on a $32^3$ latent grid; its decoded parts are re-voxelised and refined by the
  $1024^3$ model. A keep channel generated with the latent prunes the voxels that do not belong to a part. Both models read the
  rendering of the labelled surface and the shape latent of the shell. The asset is the one of Figure~\ref{fig:stage1}; its part
  voxels and its part meshes are drawn with the parts moved apart.}
  \label{fig:stage2}
\end{figure}

\paragraph{Stage II: part-latent cascade.}
Stage~II turns the voxels of every part into a surface. It generates all parts of an object jointly, as one sequence of TRELLIS.2
shape-latent tokens in which token $i$ has a cell position, the index $k_i$ of its part and a latent $x_i\in\mathbb{R}^{32}$
(Figure~\ref{fig:stage2}). Generating the parts jointly lets neighbouring parts agree on their common border, and a learned part
embedding added to every token tells the parts apart. Following the cascade of TRELLIS.2's shape generator, Stage~II consists of two
models, initialised from the TRELLIS.2 image-to-shape flow transformers for $512^3$ and $1024^3$
resolution: the $512^3$ model fixes the surface of every part on a coarse latent grid, and the $1024^3$ model refines these parts
on a finer grid. Both read the shape latent of the shell through a rotary cross-attention branch of the
form of Eq.~\eqref{eq:rope}, which ties every part to the input surface, and, as in Stage~I, take the rendering of the labelled
surface as their image condition.

\emph{Keep channel.} The voxels of Stage~I are a coarse proposal of where each part lies, and Stage~II, which shapes the surface of
the part, revises it. Following OmniPart~\cite{omnipart}, which marks the voxels to discard in an extra latent channel, each token
therefore carries one more channel $\kappa_i$, generated jointly with the latent, whose target is $+4$ where the voxel belongs to the
part and $-4$ where it does not:
\begin{equation}
  \mathcal{L}_{\mathrm{II}}=\mathbb{E}\,\bigl\lVert v_\theta^{x}-(\epsilon^{x}-x_0)\bigr\rVert_2^2
  +\lambda\,\mathbb{E}\,\bigl\lVert v_\theta^{\kappa}-(\epsilon^{\kappa}-\kappa_0)\bigr\rVert_2^2,
  \qquad \kappa_0\in\{+4,-4\},\quad \lambda=\tfrac{1}{16}.
  \label{eq:keep}
\end{equation}
Removing voxels is not enough: the proposal is a set of coarse voxels, and a surface generated only inside it would be cut off
wherever the part extends beyond it. The token set of a part is therefore its Stage-I voxels extended by a one-voxel ring of
candidates that touch another part or the shell, and after sampling only the tokens with positive $\kappa$ are decoded. The model
can thus both remove voxels from the proposal and claim neighbouring voxels that the proposal left out, so that the surface of a
part is complete and smooth at its border instead of following the outline of the coarse voxels.

\paragraph{Conditioning augmentation.}
PartFill has to place the border of every part where its complete shape ends, which is not where its condition ends: the labels
partition the surface, whereas a complete part continues under its neighbours. It does so in a cascade, Stage~I from the surface
labels and Stage~II from the voxels of Stage~I. Trained on clean conditions, however, a stage learns to copy their borders: in
training every label border and every voxel set is derived from the ground-truth part and coincides with it. Copying leaves the
borders where the condition puts them, not where the complete parts end. Stage~II has a second reason not to
copy: Stage~I works on a $64^3$ grid and locates a border only to within a voxel. As in cascaded diffusion models~\cite{cdm}, we
therefore augment the condition of both stages in training. Each stage
then takes from its condition which part a region belongs to and infers from the shape where the complete part ends, which
strengthens its completion. In Stage~I, the borders between the surface labels are shifted: each border is moved into one of its
two parts by up to four voxels, by an amount that varies smoothly along the border, so that it no longer coincides with the border
of the part. The loss also gives three times the weight to the regions that no label covers, where the
model has to generate rather than copy. In Stage~II, the input voxels are perturbed with merged and split parts, eroded parts,
voxels swapped with a neighbouring part and stray voxels near the shell, sampled from statistics of Stage~I's outputs, and then
extended by the ring of candidates. The keep channel takes its target from the ground-truth part, so the model learns to decide the
border in both directions: to remove the voxels that do not belong to the part and to claim the candidates that do.

\paragraph{Implementation details.}
Stage~I is sampled in 25 steps and the two Stage-II models in 12 steps, with classifier-free guidance~\cite{cfg} of scale 2.0; image and
shell conditions are dropped at random in training to provide the unconditional branch.
The frozen TRELLIS.2 shape decoder turns the kept tokens of each part into a mesh, which a non-learned post-process
converts into a closed mesh.

\subsection{Task Flows}
\label{sec:flows}

A task flow turns the named parts into what its task consumes (Figure~\ref{fig:teaser}). All tasks share the labelling models; a
task is defined by its rule set, by how its parts are made (completed by PartFill, or cut from the input surface) and by the flow
that follows.

\paragraph{Articulation.}
Under the articulation rules, the flow proposes a joint for every moving part: its type (revolute, prismatic, continuous or fixed),
axis and range. Candidate axes and pivots are first measured on the geometry of the part, such as the hinge edge of a door or the
sliding direction of a drawer, and a multimodal LLM picks the type and the candidate of every joint. The LLM then reviews every
part from textured renders and states how it moves: the side of a hinge, how far the part opens or slides, whether a knob turns
between stops, and the real height of the object. Each joint is checked on the geometry: the part must be free to move along it, a
hinge must run along an edge of the part, and the part must touch its parent. A part that does not touch its parent is attached
to the part it touches, and a joint that fails otherwise is replaced by the candidate that the LLM picks among the edges and axes
of the part's bounding box. The range of every joint is first given by the LLM from common sense, as stated in its review, and is then adjusted to the
geometry of the asset, for instance to its scale and to the floor on which the object stands. A lid, a screen or a door that the geometry
finds standing open in the input, and that the LLM confirms to be shown open, receives a range that first closes it. The output
is a URDF over the part meshes.

\paragraph{Rigging.}
The rigging flow starts from a learned rigger and corrects its skinning weights with the parts of the rigging rules: the carried
parts of step~1 and the body segments of step~2. SkinTokens~\cite{skintokens} predicts a skeleton and skinning weights for the
whole character; the flow keeps the skeleton and changes the weights in two places. First, a carried object moves as one piece. A
multimodal LLM looks at every carried part in renders of the character and states whether the part is rigid or deforms, and
which body segment carries it. A rigid part, such as a weapon, a shield or a backpack, is bound to the bone of that segment, with
a short blend where the part meets the body; a part that deforms, such as a cape or a skirt, stays with the weights of the
rigger. Second, these weights no longer leak between parts. SkinTokens predicts weights at points sampled on the surface, and
every vertex receives the weights of the sampled points nearest to it in space. Surfaces that lie close together without
belonging together, such as the two legs, a skirt and the leg beneath it, or a sheathed sword and the hip, therefore share
weights, and they tear when the character moves. The flow lets a vertex take its weights only from the sampled points of its own
part. Within the body, a vertex may also use the points of the segments next to its own in the skeleton template, such as the
upper arm and the hand for a vertex of the forearm, so that the weights still blend across a joint.

\paragraph{3D printing.}
Under the 3D-print rules the pieces are cut from the input surface along the label borders and capped, so that each piece is
watertight and keeps the outer surface of the input. Each piece is then laid on the bed in a stable pose: among the poses in which
it rests firmly, the flow takes the one that needs the least support while keeping support marks off the surfaces seen from the
front. The pieces are exported as STL files; a coloured 3MF holds the assembled model.

\paragraph{Export.}
The parts are simplified to a face budget, unwrapped part by part into one shared atlas, and baked from the textures of
the input (base colour, normals, metallic-roughness). Every chart of the atlas thus belongs to one part, and a part-ID map marks
the part of every texel, so that a part can be re-textured on its own, as the car body in Figure~\ref{fig:teaser}. The parts can also be exported as quad meshes, remeshed part by part or as one
surface in which the smoothed part borders act as feature lines (Section~\ref{sec:quad}).

%% file: sections/05_experiments.tex
\section{Experiments}
\label{sec:experiments}

We first describe the data on which the learned models are trained (Section~\ref{sec:data}). We then evaluate the decomposition
itself against recent part methods (Section~\ref{sec:quality}), ablate its components (Section~\ref{sec:ablation}), and apply the
parts to four downstream tasks (Section~\ref{sec:downstream}).

\subsection{Training Data}
\label{sec:data}

\paragraph{Parts from scene graphs.}
All models are trained on raw 3D assets whose parts are the geometry nodes of each asset's scene graph, as the
artist modelled them. This gives part annotations at a scale that manual labelling cannot reach, together with what a surface
segmentation never contains: the complete geometry of every part, not only its visible surface.

\paragraph{Filtering.}
Node structure is not always a meaningful decomposition; a node may be a fragment or a material group. A
vision-language model therefore rates the parts of every asset on six aspects: clean boundaries, semantic meaning,
over-segmentation, under-segmentation, usefulness for UV unwrapping, rigging and texturing, and usefulness for 3D printing. We keep the
assets that are rated at least 4 on all six and have 2 to 16 parts, which leaves 3.0M objects for training.

\paragraph{Pre-processing.}
For every object we compute a watertight shell of the assembled parts, the outer surface a generated asset would have, and encode it
with the frozen TRELLIS.2 shape encoder. Each part is voxelised at $64^3$ for Stage~I and encoded on its own with the same shape
encoder for Stage~II. Flat-colour views of every object, in which each part has its own colour, are rendered from the six cameras of the painter. They
stand for what the labelling stage delivers at inference: the six views are the condition of TexFuse before the painter simulation
(Section~\ref{sec:texfuse}); for PartFill, the labels that the views show on the surface condition Stage~I, and one view is the
image condition of both stages.

\subsection{Part Decomposition}
\label{sec:quality}

\paragraph{Benchmark.}
We use 135 objects of PartObjaverse-Tiny~\cite{sampart3d} with at most eight annotated parts, the limit of CubePart's
interface, and 35 in-the-wild assets without annotation.

\paragraph{Baselines.}
We compare with PartLLM~\cite{partllm}, which segments named parts on the surface, and with three part generators:
OmniPart~\cite{omnipart}, CubePart~\cite{cubepart}, and Hunyuan3D-Part, the public release in which P3-SAM~\cite{p3sam} segments the
input mesh and the light version of X-Part~\cite{xpart} generates a complete part for every segment. The methods
that take part names receive the annotated ones: our system runs under the default rules with the annotated names in place of the
planner's part list, and CubePart and PartLLM are prompted with them.
OmniPart and Hunyuan3D-Part do not name their parts and are run with their default settings. Their parts are matched one-to-one to
the annotated parts, such that the total overlap is largest, and each matched part takes the name of its annotated part.

\paragraph{Metrics.}
On the input surface, \emph{name accuracy} is the share of the annotated surface whose predicted part carries the annotated name,
and \emph{per-name mIoU} averages, over the annotated names, the IoU between the faces predicted and annotated with a name. Each
completed part is compared with the annotated part of the same name, through points sampled on the surfaces of both; on the
annotated part they cover all of its faces, including those hidden inside the object. A point counts as matched when its distance to the other part is at most a threshold, which is 2\% of the diagonal of the whole
object's bounding box and thus the same for all parts of an object. \emph{Precision} is the share of the method's points that are
matched, \emph{recall} the share of the annotated points that are matched, and \emph{F@2\%} their harmonic
mean; \emph{F@5\%} is the same F-score with a threshold of 5\% of the diagonal. A name that a method does not deliver scores
zero on every measure. The measures of the completed parts are computed per part and averaged over the parts of an object, then
over the objects.

\begin{table}[!htb]
\centering
\small
\caption{Part decomposition on 135 PartObjaverse-Tiny objects. Methods that take part names are given the annotated ones; the parts
of OmniPart and Hunyuan3D-Part, which carry no names, are matched one-to-one to the annotated parts. Name accuracy and per-name mIoU
are measured on the input surface, the other four columns on the delivered, completed parts; precision and recall are taken at 2\%
of the diagonal. For Hunyuan3D-Part the mIoU is that of P3-SAM's
segmentation of the surface; OmniPart does not label the surface, and its mIoU is that of its generated parts.}
\label{tab:main}
\resizebox{\linewidth}{!}{%
\begin{tabular}{@{}lcc@{\hspace{1.5em}}cccc@{}}
\toprule
 & \multicolumn{2}{c}{\textbf{Input surface}} & \multicolumn{4}{c}{\textbf{Completed parts}} \\
\cmidrule(r{1.5em}){2-3}\cmidrule{4-7}
\textbf{Method} & \textbf{Name acc.}$\uparrow$ & \textbf{Per-name mIoU}$\uparrow$ & \textbf{F@2\%}$\uparrow$ & \textbf{F@5\%}$\uparrow$ & \textbf{Precision}$\uparrow$ & \textbf{Recall}$\uparrow$ \\
\midrule
PartLLM~\cite{partllm}       & .643 & .511 & -- & -- & -- & -- \\
OmniPart~\cite{omnipart}     & -- & .600 & .592 & .654 & .704 & .592 \\
Hunyuan3D-Part~\cite{p3sam,xpart} & -- & .522 & .651 & .724 & .761 & .667 \\
CubePart~\cite{cubepart}     & .734 & .544 & .677 & .730 & .714 & .706 \\
\midrule
\rowcolor{MeshyLime!15}
\textbf{TaskPart (ours)}      & \textbf{.840} & \textbf{.698} & \textbf{.785} & \textbf{.835} & \textbf{.797} & \textbf{.821} \\
\bottomrule
\end{tabular}}
\end{table}

\begin{figure}[t]
  \centering
  \includegraphics[width=\linewidth]{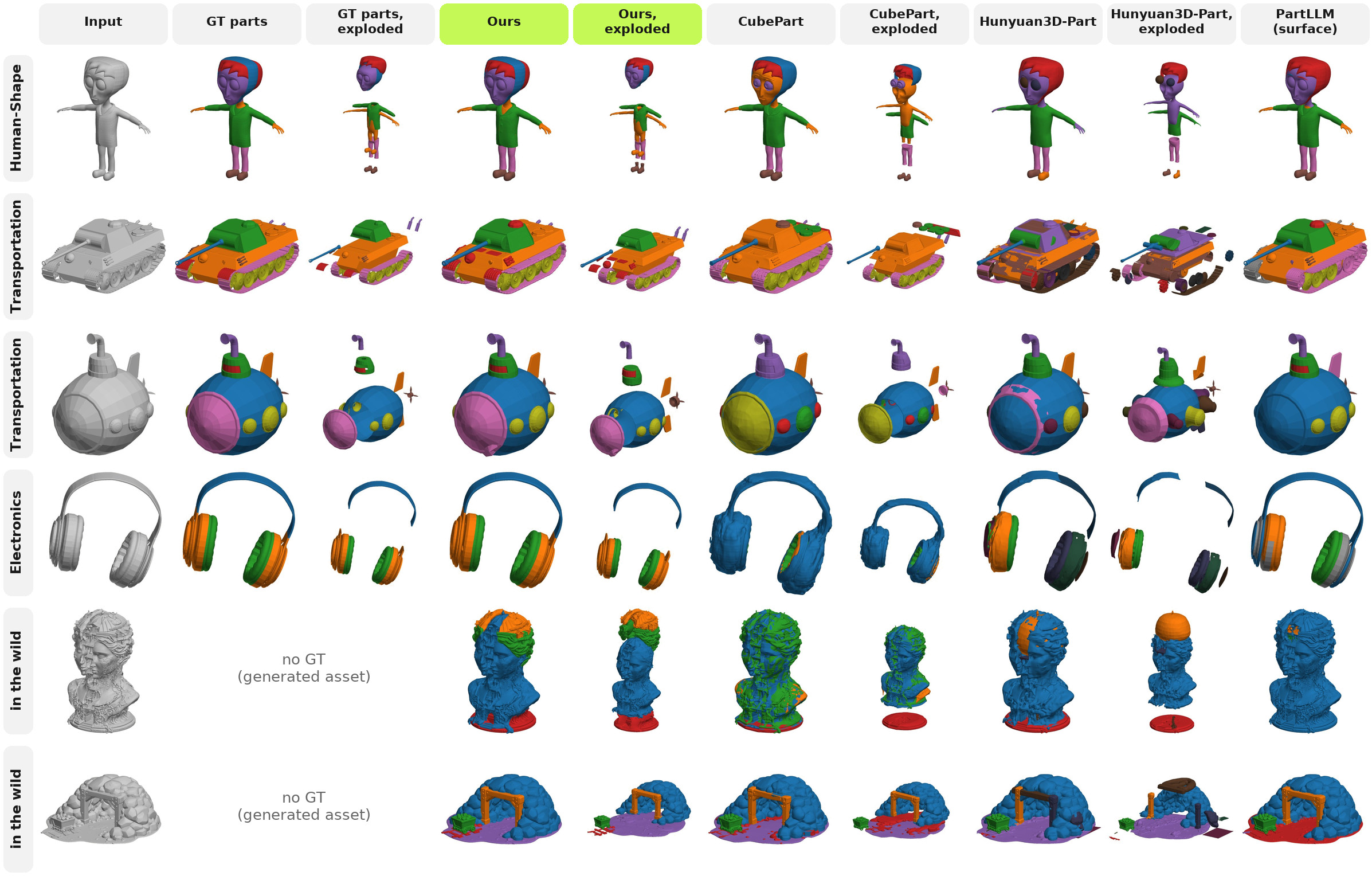}
  \caption{Part decomposition on PartObjaverse-Tiny (first four rows) and on in-the-wild assets (last two rows). Columns: input,
  annotation assembled and exploded, ours assembled and exploded, CubePart assembled and exploded, Hunyuan3D-Part assembled and
  exploded, PartLLM.}
  \label{fig:quali-split}
\end{figure}

\paragraph{Comparison on the benchmark.}
Table~\ref{tab:main} reports the results, and the first four rows of Figure~\ref{fig:quali-split} show examples. Our parts carry
the annotated name on 84.0\% of the surface, 10.6 points more than CubePart and 19.7 points more than PartLLM. CubePart puts names
on the wrong regions and merges parts: it labels the face of the character as body, and the turret of the tank is part of its
hull. The completed geometry is also closer to the annotation. Our F@2\% is .785 against .677 for CubePart, .651 for
Hunyuan3D-Part and .592 for OmniPart. At the looser threshold our parts also score highest (F@5\% .835, against .730 for
CubePart, .724 for Hunyuan3D-Part and .654 for OmniPart), and they lead in precision and in recall.

\begin{figure}[!t]
  \centering
  \includegraphics[width=\linewidth]{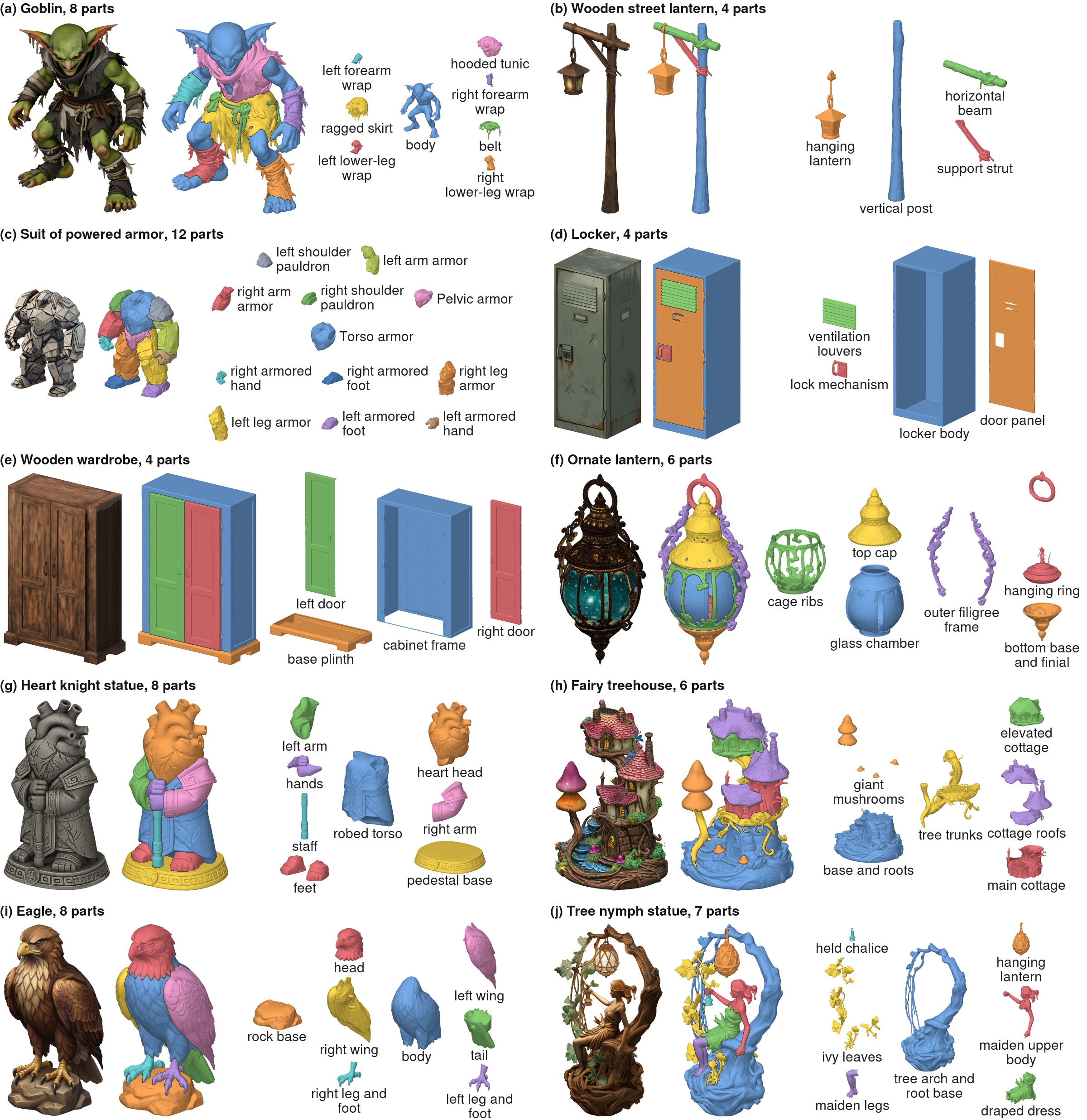}
  \caption{Results on generated assets. Each example shows the textured input, our parts assembled, and our parts exploded for
  display, each with its name. Colours only tell the parts apart.}
  \label{fig:wild-gallery}
\end{figure}

\paragraph{Comparison on in-the-wild assets.}
To measure how well the system generalises beyond the benchmark, we also test it on the 35 in-the-wild assets. These assets
have no ground-truth annotation, so two multimodal LLM judges, GPT-6 and Claude Fable~5.2, rate their decompositions blind. Our
parts are compared with those of one part generator at a time: CubePart, which receives the part names of our plan, OmniPart and
Hunyuan3D-Part. A judge sees the input and, for each of the two methods, its parts put together in place, the same parts pushed apart,
and every part on its own from the front and the back. The method names are not shown: the two methods appear as A and B, in an order drawn at random for every asset. A
judge might still prefer one side, so every comparison is judged a second time with the two methods exchanged, and the two scores
of a method are averaged. The judge scores each method from 1 to 10 on four criteria: the named parts are present and
cover the regions their names refer to, each part is a complete standalone piece, each part follows the geometry of the input,
and geometric detail is kept. OmniPart and Hunyuan3D-Part do not name their parts; against them no
names are shown, and the first criterion asks instead whether each part is one meaningful, whole component.
Table~\ref{tab:wild} gives the mean over the four criteria. Both judges rate our parts above those of all three methods, by the
widest margin against OmniPart: they both prefer our parts on 26 of the 35 assets against CubePart, on all 35 against OmniPart
and on 24 against Hunyuan3D-Part.
The last two rows of Figure~\ref{fig:quali-split} show two of these assets: CubePart spreads the hair over the whole bust and, like
PartLLM, the rails over the ground of the mine entrance, whereas our parts keep the bust, its hair, the frame, the cart and the
ground apart. Figure~\ref{fig:wild-gallery} shows our results on more in-the-wild assets.

\begin{table}[!htb]
\centering
\small
\caption{Blind judgement of our parts against those of three part generators on 35 in-the-wild assets: mean of the four criteria (scores
from 1 to 10, higher is better), averaged over both presentation orders. The last column counts the assets on which both judges
score our parts higher.}
\label{tab:wild}
\begin{tabular}{@{}lccccc@{}}
\toprule
 & \multicolumn{2}{c}{\textbf{GPT-6}} & \multicolumn{2}{c}{\textbf{Claude Fable 5.2}} & \textbf{Both judges} \\
\cmidrule(lr){2-3}\cmidrule(lr){4-5}
\textbf{Compared with} & \textbf{Ours}$\uparrow$ & \textbf{Baseline}$\uparrow$ & \textbf{Ours}$\uparrow$ & \textbf{Baseline}$\uparrow$ & \textbf{prefer ours} \\
\midrule
CubePart~\cite{cubepart}          & 7.91 & 6.58 & 7.39 & 6.48 & 26 / 35 \\
OmniPart~\cite{omnipart}          & 8.06 & 4.44 & 8.11 & 4.74 & 35 / 35 \\
Hunyuan3D-Part~\cite{p3sam,xpart} & 7.60 & 6.00 & 7.35 & 6.22 & 24 / 35 \\
\bottomrule
\end{tabular}
\end{table}

\subsection{Ablation Studies}
\label{sec:ablation}

\begin{table}[!htb]
\centering
\small
\caption{Ablation on the 135 objects, with the measures of the completed parts of Table~\ref{tab:main}. Rows A to C each change
one thing in the full system (D): A makes one painting, one fusion and one completion, without any check or repair; B replaces
TexFuse by projection and per-face voting; C replaces PartFill by cutting the labelled surface along the label borders and capping
the cuts.}
\label{tab:ablation}
\begin{tabular}{@{}llcccc@{}}
\toprule
 & \textbf{Configuration} & \textbf{F@2\%}$\uparrow$ & \textbf{F@5\%}$\uparrow$ & \textbf{Precision}$\uparrow$ & \textbf{Recall}$\uparrow$ \\
\midrule
A & No self-check or repair               & .699 & .751 & .705 & .753 \\
B & TexFuse $\rightarrow$ vote fusion     & .746 & .794 & .753 & .790 \\
C & PartFill $\rightarrow$ cut and cap    & .784 & .833 & .787 & .823 \\
\midrule
\rowcolor{MeshyLime!15}
D & Full system                           & .785 & .835 & .797 & .821 \\
\bottomrule
\end{tabular}
\end{table}

Table~\ref{tab:ablation} compares the full system with three variants that each change one component. Without any check or
repair (A), a single pass of painting already reaches an F@2\% of .699, above the other part generators of
Table~\ref{tab:main}. The checks and repairs of painting add 8.6 points of F@2\%.
Replacing TexFuse by projection and per-face voting (B) lowers all four measures, F@2\% from .785 to .746.
Replacing PartFill by cutting and capping (C) changes none of the four measures by more than one point. These measures compare a
part with the one geometry that the human annotation gives for it, whereas completion is generative: a completion can be plausible
and still differ from the annotated geometry, and it then scores lower. We therefore also let the two judges of the in-the-wild
comparison rate the two kinds of parts blind on 60 objects: the parts completed by PartFill and the parts cut and capped from the
same labels, each with an overall score from 1 to 10. Both judges rate the completed parts higher, 7.0 against 5.7 for GPT-6 and
7.1 against 5.9 for Claude Fable~5.2. The gain lies where completion acts: the completed parts are more often complete standalone
pieces.

The part-voxel VAE on which PartFill builds is close to lossless: on 3{,}000 held-out objects it reconstructs the occupancy with
an IoU of .998 and the parts with a panoptic quality~\cite{panoptic} of .980.

\subsection{Downstream Applications}
\label{sec:downstream}

We now give the parts to four downstream tasks. For articulation we compare with a method built for the task; in the other three,
the task's tool is held fixed and only the parts change.

\subsubsection{Articulation}
\label{sec:artic}

\paragraph{Benchmark and setting.}
A generated asset is one watertight outer surface: it has no interior geometry, and its parts are not separate components. We
therefore set the task as it arises for such an asset: given the watertight outer surface of an object, deliver the articulated
object. We evaluate on Lightwheel~\cite{lightwheel}, a set of kitchen and appliance assets, and compare with
Particulate~\cite{particulate}. Every asset, a CAD model, is
fused into one watertight outer surface, on which both methods work. Our flow adds joints to our parts (Section~\ref{sec:flows}), whereas Particulate predicts the moving
parts and their joints itself.

We report two sets of measures. The first is adapted from Articulate-Anything~\cite{articulate_anything} and judges the joints: a
ground-truth joint is \emph{found} when its moving part is matched to a predicted moving part; on the found joints we measure the
accuracy of the joint type, the angle between the predicted and the true axis, and the distance between the two axis lines in
units of the object's longest side; a joint \emph{succeeds} when it is found with the right motion class, an axis within
$14.3^\circ$ and an axis position within 0.05. The second is Particulate's official evaluation with its six measures. At rest, the predicted parts are matched to the
ground-truth parts and scored by the generalised IoU and the IoU of their bounding boxes (gIoU, mIoU) and by their Chamfer distance
(PC); with every joint moved to the end of its range, gIoU and PC are computed again, together with the Chamfer distance of the
whole object (OC).

\begin{table}[!htb]
\centering
\small
\caption{Articulation from the watertight outer surface on Lightwheel objects, measured on what is visible from outside. Left:
the joint measures adapted from Articulate-Anything; type, axis and position are measured on the joints a method
finds. Right: Particulate's official measures, at rest and with every joint moved to the end of its range.}
\label{tab:artic}
\resizebox{\linewidth}{!}{%
\begin{tabular}{@{}lccccc@{\hspace{1.5em}}ccc@{\hspace{1em}}ccc@{}}
\toprule
 & \multicolumn{5}{c}{\textbf{Joints}} & \multicolumn{3}{c}{\textbf{At rest}} & \multicolumn{3}{c}{\textbf{Fully open}} \\
\cmidrule(r{1.5em}){2-6}\cmidrule(r{1em}){7-9}\cmidrule{10-12}
\textbf{Method} & \textbf{Found}$\uparrow$ & \textbf{Type}$\uparrow$ & \textbf{Axis ($^\circ$)}$\downarrow$ & \textbf{Position}$\downarrow$ & \textbf{Success}$\uparrow$ & \textbf{gIoU}$\uparrow$ & \textbf{PC}$\downarrow$ & \textbf{mIoU}$\uparrow$ & \textbf{gIoU}$\uparrow$ & \textbf{PC}$\downarrow$ & \textbf{OC}$\downarrow$ \\
\midrule
Particulate~\cite{particulate} & .339 & .769 & 18.4 & .059 & .217 & .354 & .129 & .552 & .334 & .175 & .0144 \\
\rowcolor{MeshyLime!15}
\textbf{TaskPart (ours)} & \textbf{.678} & \textbf{.922} & \textbf{3.6} & \textbf{.018} & \textbf{.600} & \textbf{.554} & \textbf{.068} & \textbf{.652} & \textbf{.528} & \textbf{.089} & \textbf{.0081} \\
\bottomrule
\end{tabular}}
\end{table}

\begin{figure}[t]
  \centering
  \includegraphics[width=\linewidth]{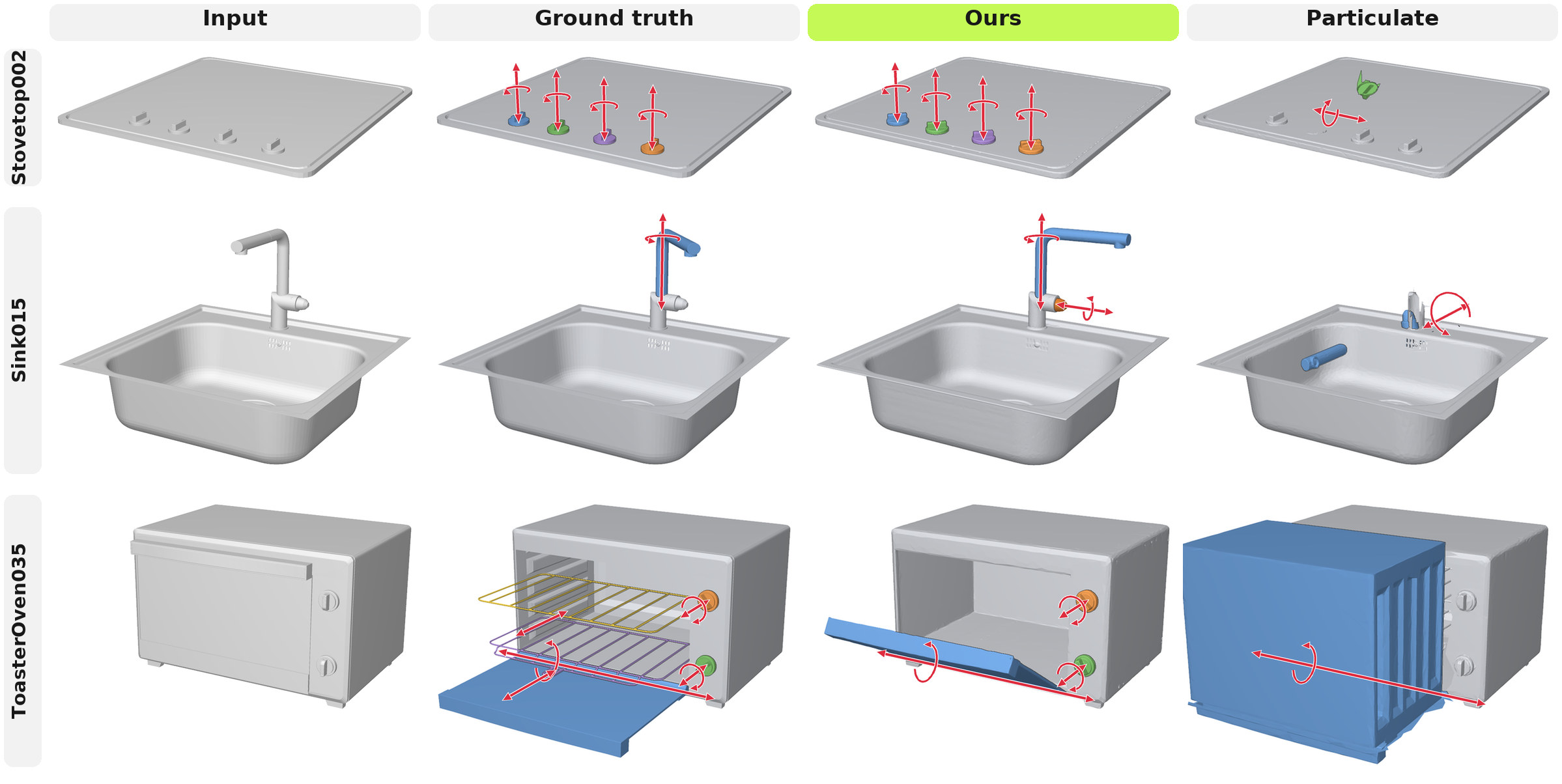}
  \caption{Articulation on Lightwheel (a stovetop, a sink and a toaster oven). Columns: input, ground truth, our flow and
  Particulate, both on the watertight outer surface. The last three are shown with every joint moved to the end of its range: each
  moving part has its own colour, a part found for a ground-truth joint takes that joint's colour, and the joint axes are drawn in
  red.}
  \label{fig:lightwheel}
\end{figure}

\paragraph{Results.}
Table~\ref{tab:artic} gives the comparison. Our flow finds 67.8\% of the joints, against 33.9\% for Particulate, and succeeds on
60.0\% of all joints, against 21.7\%. On the joints that each method finds, ours has the more accurate type (92.2\% against 76.9\%), axis
(a mean error of $3.6^\circ$ against $18.4^\circ$) and axis position (.018 against .059). Under Particulate's official measures
our flow is ahead on all six. Our parts followed by a joint stage thus do better than a state-of-the-art method that
finds the moving parts in the surface itself, which shows that the parts are fit for articulation. Figure~\ref{fig:lightwheel} shows three of the
objects.

\subsubsection{3D Printing}
\label{sec:print}

\paragraph{Setting.}
A print split should put its seams where they hide and should let the pieces print with little support. We run our print flow
on 20 objects, and compare it with printing the object whole and with a geometric
baseline that we implement, greedy plane cuts into as many pieces as ours. All are laid on the bed by the layout rule of
Section~\ref{sec:flows}. Support volume is estimated by ray casting at a $45^\circ$ overhang threshold for a 150\,mm print.

\begin{figure}[t]
  \centering
  \includegraphics[width=\linewidth]{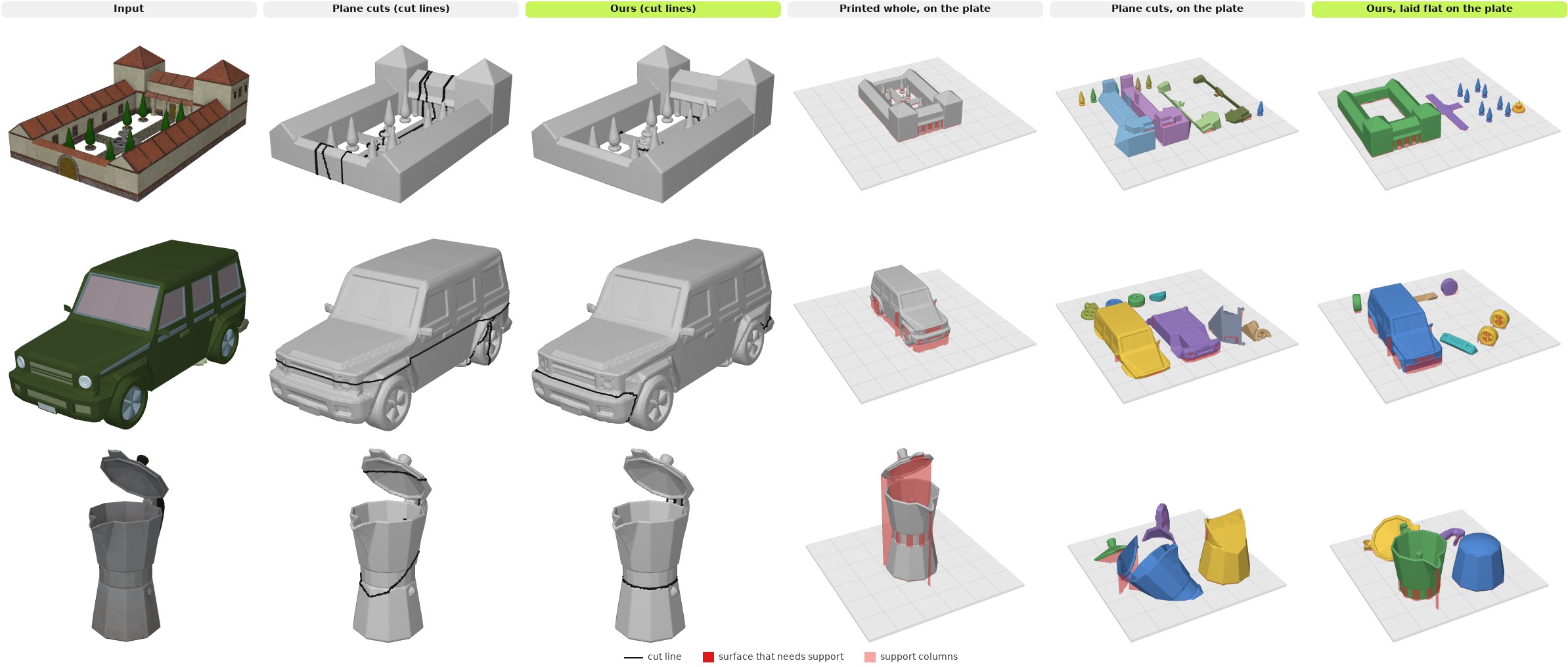}
  \caption{3D-print splits. Columns: input, the cut lines (black) of plane cuts and of our print flow, and the print bed with
  the object printed whole, with the pieces of plane cuts and with our pieces. Surface that needs support is red, and the support
  columns are pale red.}
  \label{fig:print}
\end{figure}

\paragraph{Results.}
Figure~\ref{fig:print} shows examples. The seams of the print flow hide better than those of plane cuts: 68\% of our cut line lies
in concave creases, where a seam is least visible, against 14\% for plane cuts, and our cut faces amount to 15\% of the object's
surface, against 52\%. Printing our pieces instead of the whole object reduces the support volume by 45\% (38.6 against
70.5\,cm$^3$).

\subsubsection{Export}
\label{sec:quad}
\label{sec:uv}

\begin{figure}[!htb]
  \centering
  \includegraphics[width=\linewidth]{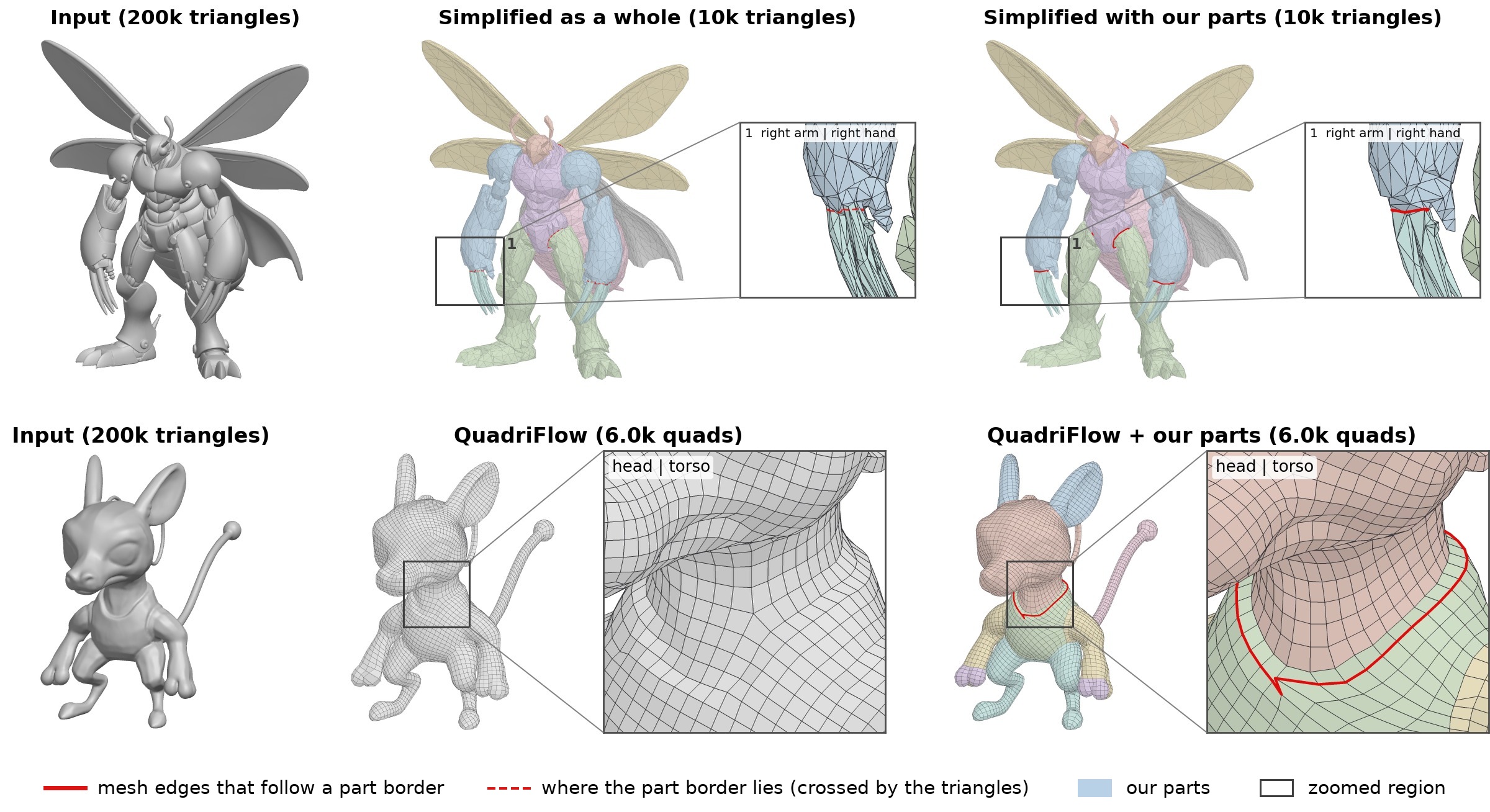}
  \caption{Simplification (top) and quad remeshing (bottom) of two in-the-wild assets, without and with our parts. Faces are
  tinted by part. With our parts the part border is a chain of mesh edges (red); in the asset simplified as a whole, the triangles
  cross the border (dashed).}
  \label{fig:quad}
\end{figure}

\begin{figure}[!htb]
  \centering
  \includegraphics[width=0.9\linewidth]{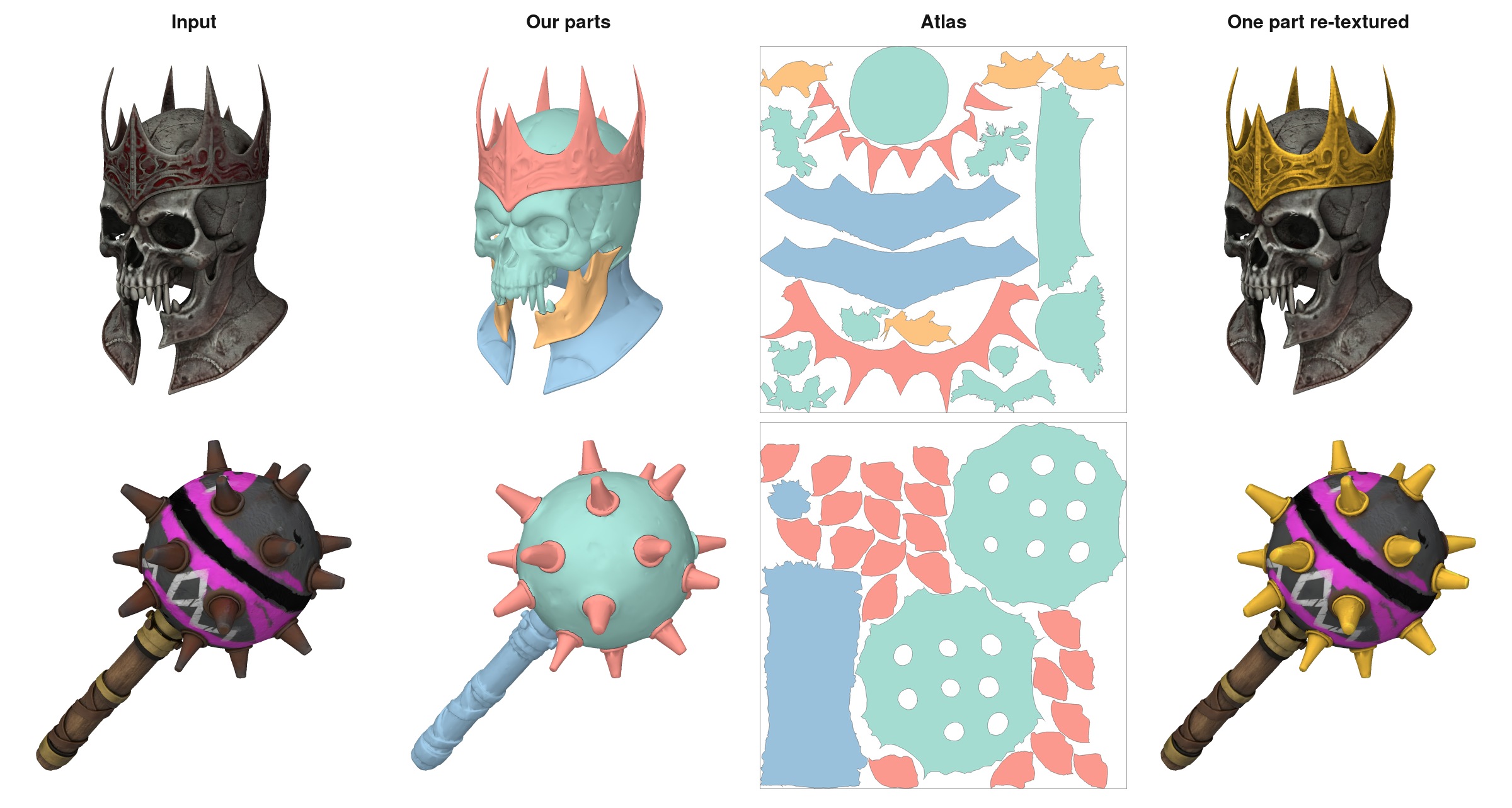}
  \caption{UV charts that follow the parts, on two in-the-wild assets. Columns: input, our parts, the atlas unwrapped part by
  part (coloured by part), and the asset after one part is re-textured through its own region of the
  atlas: the crown of the helmet and the spikes of the mace.}
  \label{fig:uv}
\end{figure}

The export flow (Section~\ref{sec:flows}) simplifies the parts, can remesh them into quads, and unwraps them into a UV atlas. A
tool for any of these steps sees only the geometry of a surface: where two parts meet on a smooth surface, their border leaves no
trace in the geometry, and the result runs across it. Our parts give the tool these borders (Figures~\ref{fig:quad}
and~\ref{fig:uv}). In simplification, every part is simplified on its own and the vertices on the part borders are kept, so that
each border stays a chain of mesh edges: on 14 in-the-wild assets simplified from 200,000 to 10,000 triangles, 0.56\% of the
surface lies on the wrong side of a part border when the asset is simplified as a whole, against 0.10\% with our parts, at the
same distance to the input surface. In quad remeshing, the smoothed part borders are passed to QuadriFlow~\cite{quadriflow} as
feature lines, which places edge loops around the joints of a character, as animation needs: on 169 rigged characters of the
RigNet benchmark~\cite{rignet}, the share of joints with a clean edge loop rises from 15\% to 31\%, close to the 35\% reached with
segments taken from the ground-truth skinning. In UV unwrapping, the parts are unwrapped one by one into a shared atlas. Every
chart then belongs to one named part, so that the texture of a part can be edited or replaced through its own region of the
atlas, without touching the other parts.

\subsubsection{Rigging}
\label{sec:rig}

Characters often hold or carry rigid objects, such as a weapon, a shield or a backpack. SkinTokens~\cite{skintokens}, a
state-of-the-art learned rigger, predicts the weights of the character as one surface and does not keep such an object rigid: it
bends when the character is posed. Its weights also leak between surfaces that lie close together without belonging together,
such as a skirt and the leg beneath it, and the surface tears in animation. The rigging flow (Section~\ref{sec:flows}) corrects
both with our parts: a rigid carried part is bound to a single bone, and a vertex takes its weights only from its own part.

\paragraph{Setting.}
We evaluate on 25 artist-made characters that carry rigid objects. On every character we compare the weights of SkinTokens
with the weights corrected by our parts, on the same skeleton and in the same poses, which come from two motion-capture clips.
We report two measures. The \emph{non-rigidity} of a rigid carried part is the root-mean-square distance between
the posed part and the best rigid placement of its rest shape, in percent of the part's diagonal. The \emph{torn area} is the
share of the surface in faces stretched to more than twice or squeezed to less than half of their rest size; we report it over
the whole surface and separately on the rigid carried parts, the body and the soft parts such as capes and skirts, regions that
were annotated by hand before any method was run.

\begin{table}[!htb]
\centering
\small
\caption{Rigging on 25 characters: SkinTokens as it is and with its weights corrected by our parts, on the same skeleton
and in the same poses (lower is better).}
\label{tab:rigval}
\begin{tabular}{@{}lcc@{}}
\toprule
\textbf{Measure (\%)} & \textbf{SkinTokens} & \textbf{With our parts} \\
\midrule
Non-rigidity of rigid carried parts & 3.33 & \textbf{2.11} \\
\midrule
Torn area, all faces                & 4.27 & \textbf{3.81} \\
\quad rigid carried parts           & 6.48 & \textbf{4.00} \\
\quad body                          & 3.87 & \textbf{3.62} \\
\quad soft parts                    & 4.56 & \textbf{4.17} \\
\bottomrule
\end{tabular}
\end{table}

\begin{figure}[!htb]
  \centering
  \includegraphics[width=\linewidth]{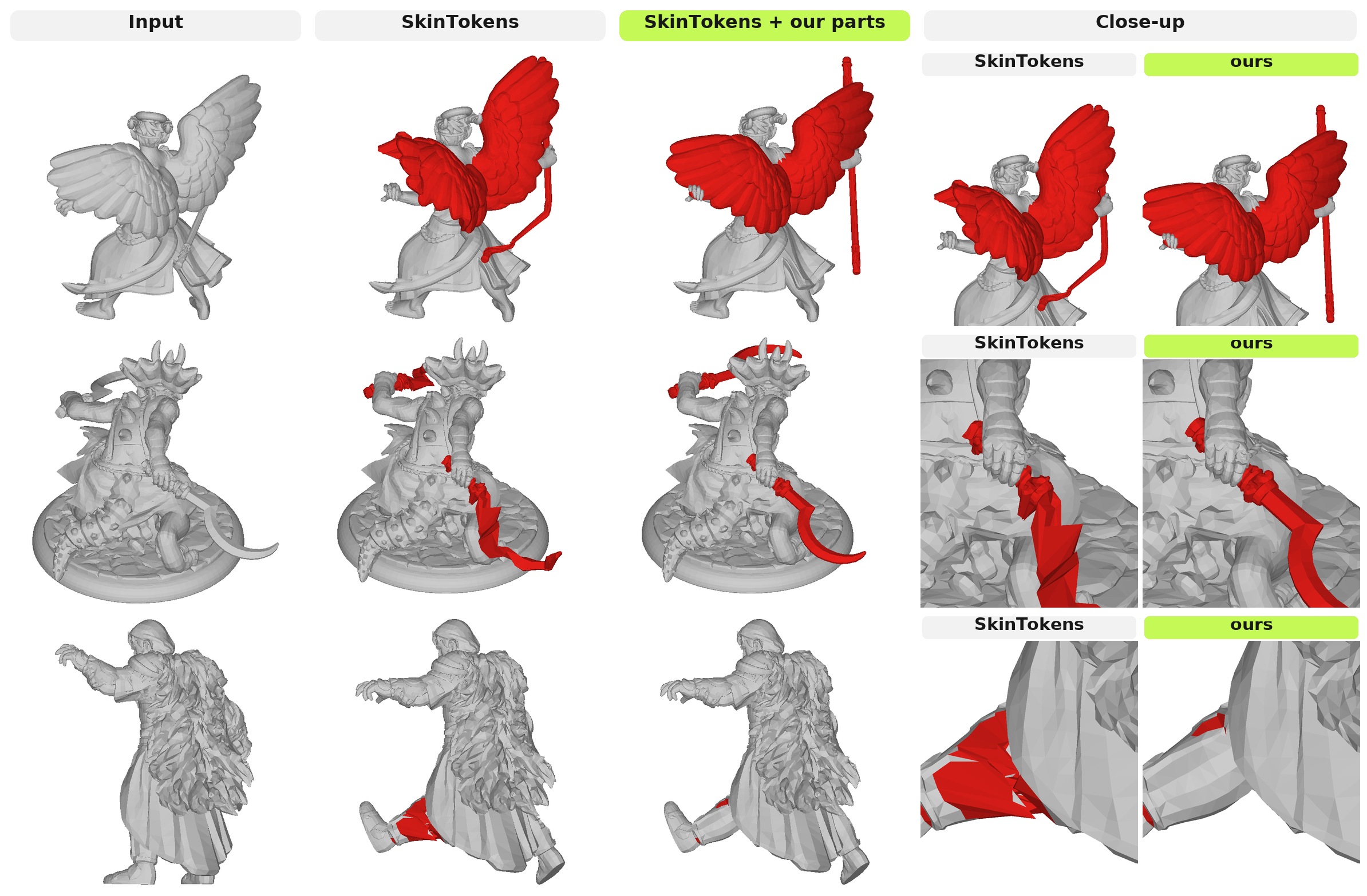}
  \caption{Rigging on three characters, each posed by one frame of a motion clip. Columns: the input, SkinTokens,
  SkinTokens with its weights corrected by our parts, and a close-up of both. Red marks what to compare. The wings and the staff
  (top) and the two weapons in the hands (middle) are bent or sheared under SkinTokens and keep their shape with our parts. In
  the bottom row red marks the torn faces where the skirt meets the leg: with our parts they almost disappear.}
  \label{fig:rig}
\end{figure}

\paragraph{Results.}
Table~\ref{tab:rigval} gives the results, and Figure~\ref{fig:rig} shows examples. With our parts the rigid carried parts stay closer to rigid: their deviation falls from
3.33\% to 2.11\% of the part's diagonal, and the torn area on them falls from 6.48\% to 4.00\%.
The surface as a whole also tears less, 3.81\% against 4.27\%, and the gain is not confined to the carried parts: the torn area
falls on the body (3.87\% to 3.62\%) and on the soft parts (4.56\% to 4.17\%). There the gain comes mostly from the restricted
transfer of the weights, which applied alone lowers the torn area by 0.22 and 0.25 points; the rigid binding applied alone
accounts for most of the gain on the rigid carried parts (a deviation of 2.28\%). The share of self-intersecting faces does not change.

%% file: sections/07_conclusion.tex
\section{Conclusion}
\label{sec:conclusion}

We presented TaskPart, a part decomposition system in which the downstream task decides what a part is. Split rules written for the task guide a
language model and an image model that name and paint the parts; TexFuse, a flow model over label textures, lifts the paintings onto
the surface in 3D; and PartFill, a part-voxel flow model with a two-level part-latent cascade, generates the complete geometry of every part. Each model is trained on an augmented
condition, so that it treats the output of the stage before it as guidance. On a benchmark with human part annotations the parts are more accurate than those of recent methods, and downstream
they help where a task needs separate, complete and meaningful pieces: joints
recovered from the outer surface that a generated asset provides, print cuts along part boundaries, edge loops at limb joints,
UV charts that belong to one part and carried objects that deform less when a rigged character is posed.

The system has limitations that follow from its design. Parts are named and painted in rendered views of the outer surface.
PartFill completes the hidden side of a part that is seen, but a part that cannot be seen from outside at all is never painted, and
is therefore not separated. The number of parts is also bounded: PartFill represents an object with at most 16 slots, so one
decomposition yields at most 16 parts.